\documentclass{article}

\usepackage[final]{neurips_2026}
\makeatletter
\renewcommand{\@noticestring}{InterpScience Workshop at NeurIPS 2026.}
\makeatother

\usepackage[utf8]{inputenc}
\usepackage[T1]{fontenc}
\usepackage{hyperref}
\hypersetup{hidelinks}
\usepackage{url}
\usepackage{booktabs}
\usepackage{amsfonts}
\usepackage{amsmath}
\usepackage{nicefrac}
\usepackage{microtype}
\usepackage{xcolor}
\usepackage{graphicx}
\usepackage{placeins}

\newcommand{\ZS}{zero-shot}
\newcommand{\po}{predictor-only}
\newcommand{\eo}{encoder-only}
\newcommand{\ff}{full fine-tuning}

\title{Detection Is Free, Diagnosis Is Not:\\
Externally Validated Failure Characterization for Latent World Models}

\author{%
  Pablo Wasinger \\
  Universidad de San Andrés, UDESA \\
  \texttt{pwasinger@udesa.edu.ar}
  \And
  Belén Götz \\
  Universidad de San Andrés, UDESA \\
  \texttt{bgotz@udesa.edu.ar}
  \And
  Gastón Castro \\
  Universidad de San Andrés, UDESA -- CONICET \\
  \texttt{gcastro@udesa.edu.ar}
}

\begin{document}

\maketitle

\begin{abstract}
A world model that plans in a learned latent space relies on two
representations: the latent its encoder produces from a frame (encoded)
and the latent its predictor produces for a candidate plan (predicted). When the world
changes and planning fails, task success alone does not say which of the
two stopped serving the planner. We propose a five-step procedure for
JEPA world models that take images as input and learn a dynamics:
(1)~apply a controlled shift of appearance, of dynamics or of both;
(2)~execute a fixed set of plans in the simulator and ask how well the
planner's cost ranks them on encoded and on predicted latents, compared with
the same test on the model in its training world; (3)~describe what changed with a frozen state
probe; (4)~test whether that change causes the failure by intervening on
what the planner sees, without retraining; (5)~adapt one module at a
time, as a check that could refute the verdict. We test it on one
LeWM-style model that we train, under three controlled shifts of a
pushing task. Under a recolor of the agent, the
cost on encoded latents ranks plans at Spearman 0.27, against 0.45 in the
training world, and adapting the encoder alone recovers no less than full fine-tuning
at any number of target episodes, and more at 100. Under a larger, slower agent (appearance and
dynamics together), it ranks them at 0.77 on encoded latents and $-0.09$ on
predicted ones; the predictor moves the agent about four times
too far, and scaling the actions it sees by one quarter, the designed
speed ratio, raises success from 0.00 to 0.28. Adapting the encoder alone
still recovers about half of full fine-tuning there, so repair alone
does not locate a failure. Under a displaced center of mass, which lowers
success mildly (0.44 against 0.57, overlapping intervals), step 2 flags
neither representation. Raw one-step prediction error and the
decodability of encoded latents register both shifts without separating
them; the error relative to a copy-last baseline and the probe's
accuracy on predicted states separate them post hoc, untested beyond
these shifts.
\end{abstract}

\section{Introduction}
\label{sec:intro}

LeWM \citep{maes2026lewm} is a joint-embedding predictive architecture
(JEPA) trained end to end from pixels: an encoder maps each frame to a
latent vector, a predictor advances that latent given the actions, and a
Gaussian regularizer prevents collapse \citep{balestriero2025lejepa}. A
planner then searches for actions whose predicted outcome lies close to
the latent of a goal image. Because the training objective does not ask
for pixels back, one may hope that the encoder keeps the state of the
scene and discards its appearance. If that held, a world that only looks
different would cost nothing, and a world that moves differently would be
the predictor's problem alone. The hope presupposes training data varied
enough to separate appearance from dynamics. LeWM is trained in a single
world, and we ask what such a model does when the world changes.

When such a model is moved to a changed world and planning fails, task
success says that it failed, not where. The planner depends on two
representations. One is the latent the encoder produces from a frame:
the current frame and the goal image reach the planner this way. The
other is the latent the predictor produces for a candidate sequence of
actions. A change of appearance may damage the first, a change of
dynamics the second, and a change of both may damage either. Our
question is which of the two representations stops serving the planner
after a change, and whether that can be read before any module is
retrained.

We propose a five-step procedure for this question and apply it to one
model. The procedure (1)~applies a controlled shift to the world;
(2)~tests, for each of the two representations, whether the planner's
cost computed on it still orders plans by their true outcome, relative to
the model in the world it was trained in; (3)~characterizes the change in
the representation that fails; (4)~tests by intervention whether that
change causes the failure; and (5)~adapts one module at a time as a
check. This paper
contributes:
\begin{itemize}\itemsep1pt \parskip0pt \topsep2pt
\item \textbf{The procedure} (Sec.~\ref{sec:method}), validated
  externally: its verdicts rest on the simulator's outcome of executed
  plans, not on the model's own error. Its first four
  steps do not retrain the model.
\item \textbf{A test of the procedure} (Sec.~\ref{sec:results}): the
  steps, in order, on three controlled shifts of a pushing task in one
  JEPA world model we train ourselves, with what each step showed and
  where it did not hold.
\item \textbf{A comparison with two common measurements}, prediction
  error and the accuracy of a linear probe that reads the state from
  latents, on the same models
  (Sec.~\ref{sec:measure}).
\end{itemize}

\section{Tracing Appearance and Dynamics Shifts}
\label{sec:method}

\begin{figure}[t]
  \centering
  \includegraphics[width=\linewidth]{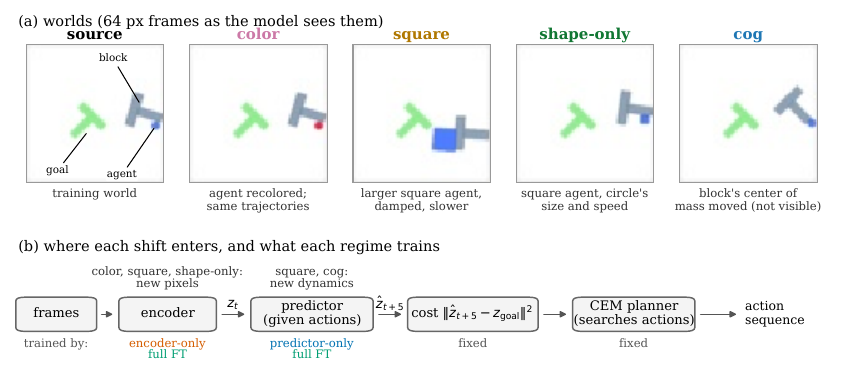}
  \caption{\textbf{Worlds and model.} (a)~One stored frame of each world,
  at the 64-pixel resolution the encoder receives; the color frame shows
  the same state as the source frame. (b)~LeWM plans with the cross-entropy method (CEM), rolling out
  candidate action sequences with the predictor and scoring the final
  predicted latent against the goal's. A recolor reaches the model through
  the encoder's input, a change of dynamics through what the predictor
  must learn. Each adaptation regime trains the encoder, the predictor or
  both; the cost and the planner are the same in every regime.}
  \label{fig:worlds}
\end{figure}

This section states the procedure we propose. It applies to a JEPA world
model that takes images or video as input and learns a dynamics in latent
space: an encoder, a predictor, and a planner that scores candidate plans
with a cost on latents. Such a model can meet two kinds of change: in
what the world looks like (\emph{appearance}) and in how it moves
(\emph{dynamics}). The procedure applies controlled shifts of one kind or
of both and tests the two representations the planner uses separately,
in five steps.

\textbf{Two representations and one cost.} The encoder maps a frame to a
latent vector $z$, and the predictor advances a latent given actions
(Fig.~\ref{fig:worlds}b). To score a candidate plan (a sequence of
actions), the planner rolls the predictor forward from the current latent
and takes the squared distance between the last predicted latent $\hat z$
and the latent $z_g$ of the goal image. We call this the \emph{latent
cost}. The planner keeps the plans of lowest cost, so it needs one thing
from the model: a plan with a lower cost should end closer to the goal.
Two representations enter the cost. The \emph{predicted} latent is the
predictor's rollout. The \emph{encoded} latent is the encoder's output for a
frame that exists: the current frame, the goal image and, when a plan is
executed, the frame it actually reaches. A representation \emph{serves
the planner} when the cost computed on it orders plans by how close they
truly end to the goal. The \emph{source} world is the one the model was
trained in, and the \emph{source model} is the model before any
adaptation.

\textbf{Step 1: a controlled shift.} A \emph{shift} is a change of the
world after training, built so that its content is known. Shifts fall in
three classes by what they change. (i)~A change of appearance alone
alters how an object is rendered and nothing in its physics: state
trajectories stay identical, so the true outcome of every plan is
unchanged and the shift reaches the model only through the encoder's
input. A visual change belongs here only if it carries no information
about the dynamics. (ii)~A physical change that does not show alters the
trajectories and leaves the rendering of every state identical, so it
reaches the model through what the predictor must have learned.
(iii)~A physical change that also shows alters both. Classes (i) and
(ii) fix by construction where the shift enters the model; class (iii)
fixes neither. None of the three fixes which representation stops serving
the planner, which is what the procedure tests. Our case study is
PushT, a task in which an agent pushes a block to a goal pose
(Fig.~\ref{fig:worlds}a), and we use one shift of each class: a recolor
of the agent (i), a displaced center of mass of the block (ii), and a
larger, slower agent (iii).

\textbf{Step 2: does each representation still serve the planner?} We
use a \emph{fixed set of plans} \citep{min2026lowerror}. For each
held-out test episode it is the planner's initial sample of $N$ plans
under the cross-entropy method (CEM), drawn before any CEM update with a seed per episode, so the
set does not depend on the model (here $N{=}300$ over 100 episodes). Each plan
is executed once in the simulator from the episode's first state, which
gives its true final distance to the goal (in PushT, the larger of two ratios: the Euclidean distance of the
agent and block positions, taken together, from their goal positions
over 20 pixels, and the block's angle error over 20 degrees; in simulator
coordinates, so a value below 1 is a success). That
distance orders the plans; we call the order the \emph{true ranking}, and
the model takes no part in it. The latent cost of the same plans is
computed twice: on encoded latents, by encoding the frame each plan actually
reaches, and on predicted latents, by rolling out the predictor from the
encoded latent of the current frame. How well a cost ranks the plans is the
Spearman correlation between cost and true final distance over the
plans of an episode, averaged over episodes, with a 95\%
bootstrap interval over episodes. We call the two numbers the
\emph{encoded ranking} and the \emph{predicted ranking}, and their
difference, encoded minus predicted, the \emph{gap}. The encoded ranking does
not involve the predictor.

\textbf{Reading the test.} A ranking value has no meaning in isolation,
since even a model in its training world ranks plans imperfectly. Each
value is therefore compared with a \emph{healthy reference}: the same
test on the source model in the source world. A value is \emph{below}
the reference when its 95\% interval lies entirely below the reference's
interval; no threshold is tuned. Only a drop counts as evidence, since
the plan sets of two worlds differ. The decision rule has two cases.
(a)~If the encoded ranking is below the reference, the \emph{encoded}
representation is flagged: latents of frames that exist no longer order
plans. The fault lies in the encoder or in the cost that reads its
latents, and the test does not separate the two. The rollout starts from
an encoded latent, so in this case the predicted ranking is not assessed.
(b)~If the encoded ranking is not below the reference but the gap exceeds
the reference's gap, under the same interval rule, the \emph{predicted}
representation is flagged: the encoder's latents still order plans and
the predictor's rollout loses that order. Otherwise nothing is
flagged. Two closed-loop
readings at the first planning step accompany the test:
\emph{availability}, whether the 300 candidates the planner's search ends
with include a plan that succeeds when executed, and \emph{selection},
whether the plan it ranks first succeeds. The test is blind to an
error all plans share, such as a misplaced goal.

\textbf{Step 3: what changed in the flagged representation?} Step 2 says
which representation lost the ranking, not how. To describe the change
we use a \emph{state probe} $W$: a ridge regression from a latent to the
state (here, agent and block position and the block angle as sine and
cosine; App.~\ref{app:protocol}), fit
once on the source model's latents of source frames and kept frozen.
\emph{Decoded} means read by $W$; distances are Euclidean over its
outputs, with positions in units of their standard deviation in the
source data. On encoded latents, we
render the same states in both worlds and measure the shift of their
latents and how much of it $W$ reads; the size of a shift is relative to
the \emph{spread} of latents, the root-mean-square distance of the source
model's test latents from their mean. On predicted latents, we measure the
\emph{predicted motion}: how far and in which direction the decoded agent
travels along a rollout, against the same probe on the real frames. This
step describes; it gives no verdict.

\textbf{Step 4: is that change the cause?} A change that accompanies a
failure need not cause it. We intervene on what the planner sees, with no
retraining, so that the claim rests on an intervention and not on a
correlation \citep{joshi2026causality}. One form imposes the measured
change on the healthy planner: the source model plans in the source world
on latents shifted as the new world shifts them. The other undoes the
measured change in the failing planner: if the predicted motion is too
large, we shrink the actions the predictor sees. The weights, the cost and the
planner stay as they are.

\textbf{Step 5: does repair agree?} We adapt one module at a time on
episodes of the new world: the encoder with the predictor frozen, or the
predictor with the encoder frozen. Step 2 makes a prediction this step
could refute: adapting the module that produces the flagged
representation should restore the ranking and the success, and adapting
the other should not. Adaptation is a check on the verdict, not its
proof: recovery alone does not locate a failure
(Sec.~\ref{sec:square}).

\textbf{Requirements and scope.} Steps 2 and 4 need a simulator that can
restore a state and execute plans; step 3 needs the state, to fit $W$;
the first intervention of step 4 needs paired renders of the same
simulator state in both appearances.
The audit of step 2 is that of \citet{min2026lowerror}, who use it within
one world. Reading it across controlled shifts against a healthy
reference, the predicted-motion measurement, the two interventions and the
order of the steps are our construction. We test it on one source model, one
environment and three shifts (Sec.~\ref{sec:results}).

\section{Setup}
\label{sec:setup}

\textbf{Model and planning.} Our models follow LeWM's architecture and
objective, at a smaller input size than the official checkpoint
(App.~\ref{app:protocol}): a ViT-tiny encoder over 64-pixel frames with a
192-dimensional latent; the predictor sees the latents of the last three
frames and the actions. One model step spans five simulator steps. The
source model is trained on the 8{,}020 training episodes of a
10{,}000-episode dataset from a weak scripted policy in
PushT (a circular agent, a T-shaped block).
To plan, the cross-entropy method (CEM) samples 300 action sequences over
five model steps, scores each by the latent cost, refits the sampling
distribution to the 30 best, and repeats 30 times. The agent executes the
best plan's five model steps and replans, within 50 simulator steps. This
is the protocol described by \citet{maes2026lewm}. Pixel distances are in
simulator coordinates, not in the 64-pixel frames. Goals are frames 24
simulator steps ahead in held-out test episodes in which the block moves at least
20 pixels, 100 episodes per evaluation; we call a start state with its
goal a \emph{window}. A \emph{simulator oracle}, the same planner with
the simulator as its model, succeeds in 94--100\% of episodes in every
world (App.~\ref{app:protocol}), so the protocol solves the task when the
dynamics are exact.

\textbf{Worlds} (Fig.~\ref{fig:worlds}a). \textbf{Color} recolors the agent. Its state trajectories are
bit-identical to the source world's (equal SHA-256 over all 2M steps), so
any change in the model's behavior comes from pixels alone.
\textbf{Square} replaces the agent with a larger square whose body loses
its velocity at every simulator step, so it moves about 5 pixels per step
instead of 20: shape, size and kinematics change together. A
\textbf{shape-only} control world gives the agent a square shape with the
circle's area and kinematics.
\textbf{Cog} moves the block's center of mass, a change of dynamics that
does not show in the frames. Every world has its own dataset of 10{,}000
episodes from the same scripted policy, split into training, validation
and test episodes in the same way; every measurement uses the test
episodes.

\textbf{Adaptation.} All results start from a single pretrained source
model. We evaluate it unchanged in each world (\emph{\ZS{}}) and
fine-tune it on $K\in\{20,100,1000\}$ target episodes in three regimes
(Fig.~\ref{fig:worlds}b): \emph{\eo{}} trains the encoder with the
predictor frozen, \emph{\po{}} trains the predictor with the encoder
frozen, and \emph{\ff{}} (``full FT'' in the figures) trains both. All
regimes share the optimizer, learning rate, epoch budget and early
stopping rule (App.~\ref{app:protocol}). Every fine-tuned model has three
fine-tuning seeds, and seeds 1 and 2 also redraw the $K$ episodes. A
model trained from scratch on all target data
(\emph{scratch}, one seed) is evaluated in color and square; shape-only
has \ZS{} and $K{=}100$ models, one seed each. We call each combination
of world, regime and $K$ a \emph{cell}.

\textbf{What we report.} Closed-loop success is the fraction of test
episodes in which, within the budget, the agent and block positions,
taken together, come within 20 pixels (Euclidean) of their goal
positions and the block within 20 degrees of its goal angle; intervals are 95\%
bootstraps over episodes and seeds. To compare regimes within a world we
use the \emph{recovery ratio}: a regime's success divided by full
fine-tuning's success at the same $K$ and seed (the same seed draws the
same $K$ episodes for every regime); 1 means as well as adapting the
whole model. Worlds differ in how hard they are for the model, so we
compare regimes within a world.

\section{Results}
\label{sec:results}

\begin{figure}[t]
  \centering
  \includegraphics[width=\linewidth]{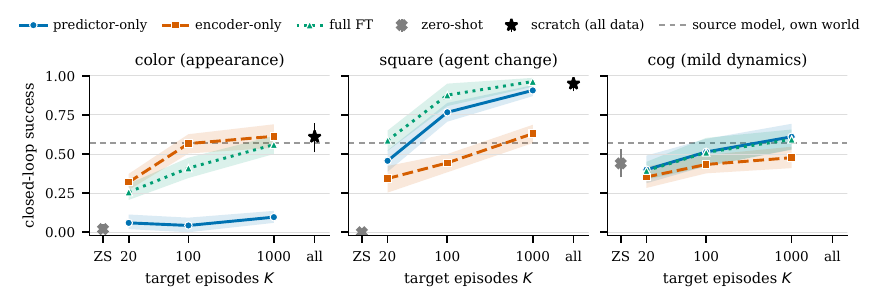}
  \caption{\textbf{Success after adapting one module at a time (step 5).}
  Closed-loop success
  against the number of target episodes $K$ for each adaptation regime
  (mean of three seeds, 95\% intervals). ZS: the unadapted source model;
  all: a model trained from scratch on all target data (one seed).
  Dashed: the source model in its own world.}
  \label{fig:dissociation}
\end{figure}

\begin{figure}[t]
  \centering
  \includegraphics[width=\linewidth]{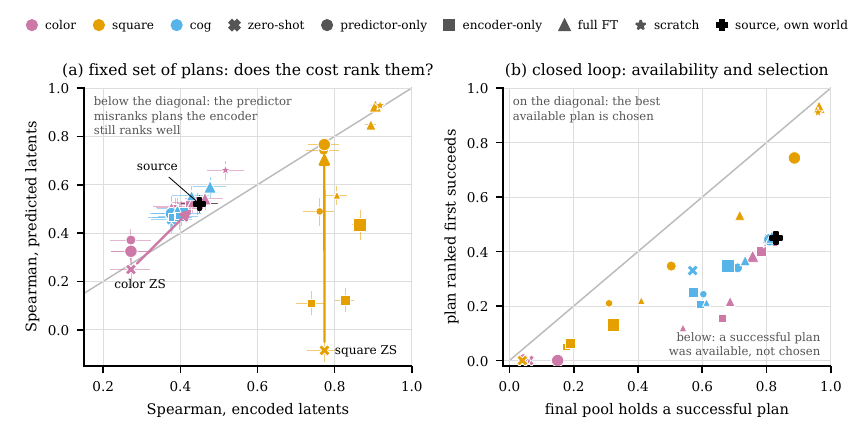}
  \caption{\textbf{The fixed set of plans for every cell (step 2).} One
  point per
  cell, the mean over its seeds; color: world; marker: regime; size grows
  with $K$; black plus: the source model in its own world, the healthy
  reference. (a)~How well the latent cost ranks the fixed set of plans
  (Spearman with the true final distance), on encoded latents ($x$) and on
  predicted ones ($y$); bars: 95\% bootstrap intervals over episodes
  (half-widths 0.01--0.07). Arrows: \ZS{} to $K{=}1000$ under \eo{}
  adaptation in color and \po{} adaptation in square.
  (b)~Availability ($x$) and selection ($y$) at the first planning step in
  closed loop.}
  \label{fig:localize}
\end{figure}

Unadapted, the source model fails in color (success 0.02) and in square
(0.00); in cog it reaches 0.44 [0.35, 0.53], against 0.57 [0.47, 0.66]
in its own world (Fig.~\ref{fig:dissociation}, Table~\ref{tab:success}).
The three shifts are step 1. For each we report steps 2 to 5 of
Sec.~\ref{sec:method} in the same order. The healthy reference of
step 2, the source model in the source world, has encoded ranking 0.45
[0.40, 0.50], predicted ranking 0.52 [0.48, 0.56] and gap $-0.07$
[$-0.10$, $-0.04$] (Fig.~\ref{fig:localize}a).

\begin{figure}[t]
  \centering
  \includegraphics[width=\linewidth]{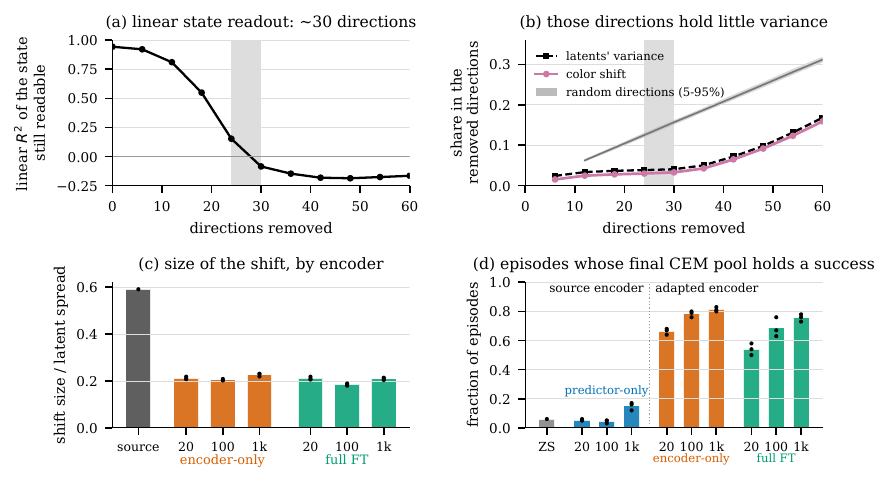}
  \caption{\textbf{The recolor leaves the state readable on average and
  shifts the latent by more than half its spread.} (a)~Linear $R^2$ for
  the state left in the source model's latents after removing, round by
  round, every direction a linear probe reads (INLP; two-fold
  cross-validation over test episodes); an MLP still reads $R^2$ 0.92
  from what is left. Shaded in (a,b): 24--30 directions removed; after 30
  a linear probe reads no state. (b)~Share of the variance of source
  latents
  (dashed) and of the color shift's energy (pink) in the removed
  directions, against the same number of random directions (band:
  5--95\% of 200 draws). (c)~Color shift between each encoder's own
  latents of the two renders, relative to their spread, for the source
  and adapted encoders.
  (d)~Availability: episodes whose final CEM candidates include a
  successful plan, at the first planning step. Bars: mean; dots: seeds.}
  \label{fig:color}
\end{figure}

\subsection{Color: a recolor with identical dynamics}
\label{sec:color}

\textbf{Step 2: ranking.} On the fixed set of plans, the latent cost on
encoded color latents ranks plans at Spearman 0.27 [0.22, 0.32], against
0.45 [0.40, 0.50] for the healthy reference; on predicted latents, at 0.25
[0.18, 0.32]. The intervals of the encoded ranking and of the reference do not
overlap, so the encoded representation is flagged. In closed loop
the planner's search ends with a successful plan among its candidates in
6\% of episodes (Fig.~\ref{fig:color}d). The weak points of this verdict:
the intervals are close, the reference is a modest ranking, and the test does not separate the encoder from
the cost.

\textbf{Step 3: what changed.} The state stays readable on average
while the latent moves. The frozen probe $W$ reads the source model's
latents of color frames at $R^2$ 0.82--0.86, against 0.91--0.98 on source
frames (ranges over the real frames at horizons $h=1,\dots,25$).
Rendering the same 500 test states in both colors gives the shift
$\Delta=z_{\text{color}}-z_{\text{source}}$ of each state's latent; its
norm averages 0.59 of the spread (Fig.~\ref{fig:color}c), and 98\% of its
energy (squared norm, summed over states) varies from state to state, so
it is not a constant offset that would cancel in the cost. The shift
spreads over the latent like the variance: the roughly 30 of 192 directions
that iterative nullspace projection (INLP, \citealp{ravfogel2020inlp})
removes before no linear probe reads the state (an MLP still does;
App.~\ref{app:subspace}) hold 4\% of the variance and 3\% of the shift's
energy (Fig.~\ref{fig:color}a,b). The part of it that reaches the six directions $W$ reads moves
the decoded state by 0.58 (mean Euclidean distance over $W$'s six
outputs), more than the true state moves in one model step (0.46, same
distance), and a cost on the decoded state ranks the
fixed set no better than the latent cost (App.~\ref{app:negative}).

\begin{figure}[t]
  \centering
  \includegraphics[width=\linewidth]{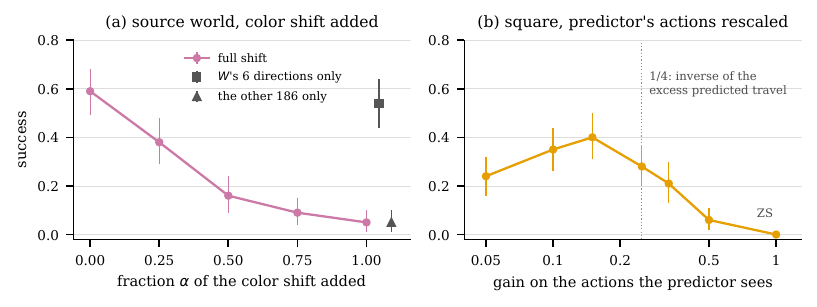}
  \caption{\textbf{Intervening on what the planner sees (step 4).} Success of the
  unadapted source model on 100 test windows, with 95\% episode intervals.
  (a)~Planning in the source world on $z+\alpha P\Delta$: $P$ the
  identity (line), the projector onto the six directions $W$ reads, or
  onto the other 186 (markers at $\alpha=1$). (b)~Planning in square with
  the predictor seeing $g\,a$ for every action $a$; $g=1$ is \ZS{}.}
  \label{fig:interventions}
\end{figure}

\textbf{Step 4: intervention.} Imposed on the healthy planner, a
quarter of the shift costs 0.21 [0.10, 0.32] of success. The source model
plans in the source world on $z+\alpha P\Delta$, with $\Delta$ obtained
by rendering every frame the planner encodes, goal included, a second
time in color (App.~\ref{app:interventions}): success is 0.59 at
$\alpha=0$, 0.38 at $\nicefrac14$ and 0.16 at $\nicefrac12$
(Fig.~\ref{fig:interventions}a). With $P$ the identity and $\alpha=1$,
the color world by construction, it is 0.05, against 0.06 for the
planner in the color world on the same windows. Split with the six
directions $W$ reads (not the 30 INLP directions), the shift inside them
moves $W$'s readout as the full shift does and gives 0.54 [0.44, 0.64]
(paired difference to $\alpha=0$: $-0.05$ [$-0.14$, 0.03]); outside them
it leaves $W$'s readout unchanged while other linear readouts shift (a
probe there reads $R^2$ 0.92; App.~\ref{app:subspace}), and gives 0.05.
The split is confounded with size: $W$'s directions hold 1.6\% of the
shift's energy (a random six-dimensional subspace, 3.1\%) and 99\% of the
latent cost on the planner's candidates lies outside them
(App.~\ref{app:windows}). Their share, about 0.12 of the shift's norm,
predicts a loss of about 0.1 from the curve above, in line with the
$-0.05$ observed, so the split shows no tolerance specific to $W$'s
directions.

\textbf{Step 5: adaptation.} Encoder-only adaptation reaches 0.32, 0.57
and 0.61 at $K=20$, 100 and 1000, against 0.26, 0.41 and 0.56 for full
fine-tuning (recovery ratios 1.25, 1.38 and 1.10; the interval lies above
1 only at $K{=}100$; Fig.~\ref{fig:dissociation}). Predictor-only
adaptation reaches 0.04--0.10, up to 1000 episodes at the shared learning
rate (ratios 0.11--0.23, with an interval reaching 0.44 at $K{=}20$). The
fixed set moves with success: the encoded ranking stays low while the
encoder is frozen and returns to the reference's level when the encoder is adapted
(Fig.~\ref{fig:localize}a); a successful plan is available in 4--15\% of
episodes after predictor-only adaptation, against 54--81\% with an
adapted encoder (Fig.~\ref{fig:color}d). Step 5 agrees with step 2.
Adapted encoders shrink the shift between their own latents of the two
renders to 0.18--0.23 of the spread (Fig.~\ref{fig:color}c), a
measure of invariance, not of fit to the frozen predictor. A source-encoder shift of that
relative size ($\alpha$ between $\nicefrac14$ and $\nicefrac12$) gives
0.38 to 0.16, below the 0.57 and 0.61 of encoder-only models with 100 or
more episodes, so size alone does not account for the recovery. A global map from color to source latents
reaches at most 0.07 (App.~\ref{app:negative}).

\begin{figure}[t]
  \centering
  \includegraphics[width=\linewidth]{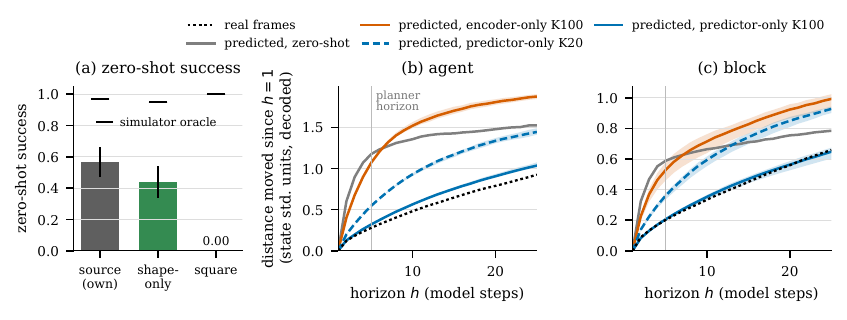}
  \caption{\textbf{The source predictor's rollouts move the square agent
  too far.} (a)~Zero-shot success with 95\% intervals; ticks: simulator
  oracle. Shape-only sits at 0.44 against 0.57 (intervals overlap, one
  seed); square drops to 0.00.
  (b,c)~Distance the decoded agent and block travel from the first
  predicted step (decoded; median over test windows), for predicted
  rollouts in square and for the real frames read by the same probe. Encoder-only and predictor-only: mean of
  three seeds; band: range over seeds.}
  \label{fig:square}
\end{figure}

\subsection{Square: a larger, slower agent}
\label{sec:square}

In the shape-only world the source model plans at 0.44 \ZS{} (one seed), against 0.57 in
its own world and 0.00 in square, and 100 target episodes in any regime
give 0.49--0.54 (Table~\ref{tab:success}). Shape alone costs far less than
square loses, consistent with square's loss coming mostly from the size,
the kinematics or both.

\textbf{Step 2: ranking.} The latent cost on encoded square latents ranks
the fixed set at Spearman 0.77 [0.73, 0.81], not below the reference, and
on predicted latents at $-0.09$ [$-0.13$, $-0.04$]: a gap of 0.86
[0.78, 0.92], against $-0.07$ [$-0.10$, $-0.04$] for the reference. The
predicted representation is flagged: the encoder's
latents of square frames order plans and the predictor's rollouts do
not. The predicted ranking alone is also below the reference's (0.52 [0.48,
0.56]), so the flag does not rest on the gap. The planner's search ends with a successful plan among its
candidates in 4\% of episodes.

\textbf{Step 3: what changed.} The predicted motion describes the change
(Fig.~\ref{fig:square}b,c). At the planner's horizon of five model steps,
the source predictor moves the square agent 1.18 standard deviations,
against 0.28 in the real frames: about four times as far, which is also
the designed ratio of agent speeds (about 20 against 5 pixels per step).
In windows where the agent moves, the median cosine between the predicted
and the true displacement is 0.91 (1.00 in the source world); along the
true direction the predicted displacement is 2.4 times the true one (the
\emph{overshoot}), and sideways it is 0.94 of the true length (0.09 in
the source world). The block, too, moves too far. In the source, color
and cog worlds predicted and real motion agree (App.~\ref{app:motion}). $W$, fit on
encoded latents, may extrapolate on predicted ones far from them.

\textbf{Step 4: intervention.} We undo the excess in the failing
planner: the source predictor receives $g\,a$ for every action $a$,
planned or executed, while the simulator receives $a$
(App.~\ref{app:interventions}). Three ratios of the excess measure
different things: travel distance (1.18 against 0.28, about four), the
median length of displacements (3.1; App.~\ref{app:motion}) and the
overshoot (2.4). The gain $g=\nicefrac14$ inverts the first, which
matches the designed speed ratio, and is one of the gains from 1 to 0.15
fixed before any intervention run. It raises \ZS{} success in square from 0.00 to 0.28 [0.20, 0.37] without retraining
(Fig.~\ref{fig:interventions}b), and a successful plan is available at
the first planning step in 40\% of episodes, against 6\% at $g=1$ on the
same windows (intervention runs; 4\% in the main run). This is consistent with the overestimated motion
contributing to the failure. Most of the distance to adapted models
remains: predictor-only adaptation with 100 episodes reaches 0.77. Two
lower gains were chosen after those results; every gain from $\nicefrac1{10}$ to
$\nicefrac13$ gives 0.21 to 0.40, and the best, 0.40 at $g=0.15$, is
selected on the same windows and therefore optimistic.

\textbf{Step 5: adaptation.} Predictor-only adaptation recovers 0.78,
0.87 and 0.94 of full fine-tuning's success, encoder-only 0.59, 0.51 and
0.65 (Fig.~\ref{fig:dissociation}). Predictor-only adaptation acts on
what steps 2 and 3 measured: with 100 episodes the gap is 0.03
[$-0.02$, 0.07], down from 0.86 though still above the reference's; the predicted agent motion is close to
the real one (0.31--0.32 in all three seeds; overshoot 0.86--0.90) and
success is 0.77. Encoder-only adaptation does not: at $K{=}100$ the
gap stays at 0.70 [0.65, 0.76] and the motion, as read by $W$, is almost
unchanged (1.06--1.08; overshoot 2.6--2.8). It still plans at 0.44, about
half of full fine-tuning, with a successful plan available at the first
planning step in 18--32\% of episodes. Here step 5 does not hold cleanly:
judged by success alone, adapting the encoder would count as a partial
repair of a failure that steps 2 to 4 place in the predicted
representation. That recovery is unexplained, and $W$'s validity on
adapted encoders is not established (App.~\ref{app:negative}).

\subsection{Cog: a displaced center of mass}
\label{sec:cog}

\textbf{Step 2.} The encoded ranking, 0.38 [0.32,
0.43], overlaps the reference, and the predicted one stays near it
(Fig.~\ref{fig:localize}a), so neither representation is flagged.
\textbf{Step 3.} Predicted and real agent motion agree (0.73 against
0.74; App.~\ref{app:motion}). \textbf{Step 4.} With no measured change,
no intervention applies. \textbf{Step 5.} Predictor-only adaptation
matches full fine-tuning (ratios 1.01--1.03) and encoder-only is below it
at $K{=}1000$ (0.80 [0.70, 0.91]). Adaptation leans toward the predictor, which step 2 did not flag.

\subsection{Across shifts}
\label{sec:localize}

\textbf{Do steps 2 and 5 agree?} Step 2 flags the encoded representation in
color, the predicted one in square and neither in cog
(Fig.~\ref{fig:localize}a). Step 5 agrees in color; agrees in square,
except that the encoder alone recovers about half; and leans toward the
predictor in cog. Scratch models reach 0.61 in color and 0.95 in square, as
do the best adapted models at $K{=}1000$. Step 2 costs 300 executed plans per episode and no training;
step 5 costs a sweep of fine-tuning runs.

\textbf{What limits success after adaptation?}
Fig.~\ref{fig:localize}b follows each cell in closed loop through
availability and selection. Availability is the pool the cost-guided
search ends with, so it also depends on the cost. Adaptation restores it from 6\% in color and 4\% in square. What remains is a selection gap present without any shift: in its own world
the source model has a successful plan available in 83\% of episodes and
ranks one first in 45\%, and adapted color and cog models at $K{=}1000$
sit near that point. The latent cost often ranks a failing plan above a successful one (cf.\ \citealp{singh2026objective}).

\begin{figure}[t]
  \centering
  \includegraphics[width=\linewidth]{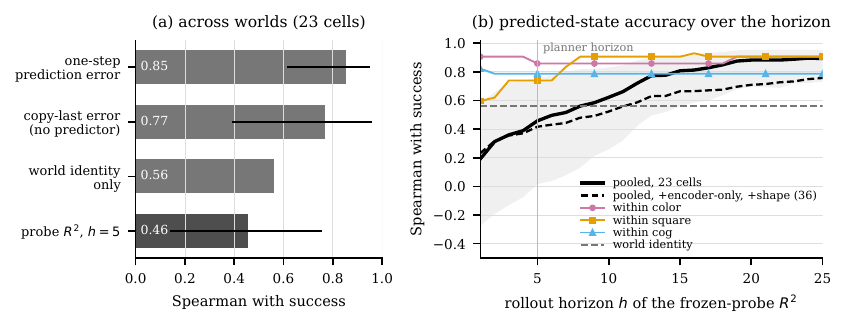}
  \caption{\textbf{Common measurements across worlds.} (a)~Spearman
  correlation of success, across the 23 cells of the \ZS{},
  \po{}, \ff{} and scratch regimes, with one-step prediction error (sign
  flipped), with the error of a copy-last baseline that does not run the
  predictor, with a baseline that knows only each cell's world, and with
  the frozen probe's $R^2$ on states predicted five steps ahead (95\%
  bootstrap intervals over cells, stratified by world). (b)~The same
  correlation for the probe's $R^2$ at every horizon $h$: pooled over the
  23 cells (band: 95\% interval), pooled over all 36 cells including
  encoder-only and shape-only, and within each world.}
  \label{fig:measure}
\end{figure}

\subsection{What common measurements tell and what they do not}
\label{sec:measure}

We correlate success with candidate metrics across the 23 cells of the
\ZS{}, \po{}, \ff{} and scratch regimes (Fig.~\ref{fig:measure}a).
Worlds differ in difficulty, so a metric can correlate with success
across worlds merely by recognizing the world; a baseline that knows only
each cell's world reaches Spearman 0.56. App.~\ref{app:artifacts} lists
six measurement choices, each of which changes a conclusion.

\textbf{One-step error.} All error metrics are negated, so that a
larger value is better for every metric. One-step prediction error, the quantity the model is
trained on, orders success at 0.85. Within one environment it stops tracking planning after one epoch
of fine-tuning \citep{cheung2026onestep}; our cells differ by shift and
regime. The error of a
copy-last baseline, which predicts that nothing moves and does not run
the predictor, does almost as well (0.77), and the two correlate across
cells (0.62), since both grow with how far latents move per step in each
world. Given copy-last error, the partial correlation of one-step error
with success is 0.75 [0.22, 0.91]. Raw, it does not separate the two
failures: before adaptation it is 0.52 in both color and square (mean
squared error; 0.06 in cog), although step 2 flags a different
representation in each; latent scales differ across worlds, so the
equality itself says little. Its ratio to the copy-last error does
separate them (13 in square, about 1 in color, against about 0.07 in
the source world, with one-step error 0.023 and copy-last 0.31), from the
same offline
data and without a simulator. Its denominator varies 13-fold across worlds
(App.~\ref{app:artifacts}, item 3), so the ratio enters no correlation
across cells.

\textbf{Decodability.} On encoded latents, each world's own probe reads the
state at $R^2$ 0.84--0.88 in color and 0.83--0.88 in square, against
0.91--0.98 in the source world, and the frozen $W$ drops more in square
(0.76--0.78) than in color (0.82--0.86), although the cost on square's
encoded latents ranks plans no worse than the reference
(Sec.~\ref{sec:square}). Static decodability thus registers a shift without locating it. Applied to the predictor's
rollouts, the frozen probe separates the two shifts, also without a
simulator: from one to five predicted steps its $R^2$ goes from 0.84 to 0.69 in color and from 0.55 to $-0.05$ in square. Across cells, the
probe's $R^2$ on states predicted five steps ahead orders success at 0.46,
below the world baseline. It grows to 0.89 at 25 steps
(Fig.~\ref{fig:measure}b), a horizon not fixed in advance, and falls to
0.76 with the encoder-only and shape-only cells, and we treat it as exploratory. Within each world every horizon
orders success, as would anything that improves
with adaptation \citep{peyrard2026patterns}.

\section{Related work}
\label{sec:related}

\textbf{Adapting world models under shift.} Visual shifts are often met in the encoder, by disentangling
(DARLA, \citealp{darla2017}) or by self-supervised updates at deployment (PAD, \citealp{pad2021}). AdaJEPA \citep{adajepa2026}
adapts LeWM at test time and finds predictor updates sufficient when the block changes geometry
but less effective under visual shifts. We find the same ordering with
offline fine-tuning and test one mechanism per failure by
intervention.
JEPA-TTT \citep{jepattt2026} adapts the predictor under dynamics shifts
with the encoder fixed, as in our square results. PhyLatent
\citep{phylatent2026} finds appearance-only perturbations that change
LeWM's actions and, like other remedies
\citep{rcaux,ffjepa,subjepa2026}, acts in training.

\textbf{Diagnosing latent world models.} \citet{min2026lowerror} compare costs of predicted and re-encoded realized endpoints of identical
candidates to separate representation, dynamics and decision failures in
one world. ACPC \citep{acpc2026} rolls clean and perturbed views of one history forward under the same actions; our paired color
renders are its single-frame counterpart (also ATM,
\citealp{atm}). \citet{singh2026objective} attributes LeWM's bottleneck
to the planner's objective, matching our selection gap. LeWM's encoder reads no velocity from one frame \citep{frozenframe2026}, so our probes exclude it; rollout errors
grow with the horizon
\citep{locatello2026transient,ross2011dagger,ranzato2016exposure}. Planning-time diagnostics
\citep{operatorf,uwmjepa} and evidence that prediction error tracks
control poorly \citep{objmismatch,controltheory} motivate our audit.

\textbf{Probes and their limits.} \citet{klindt2026lejepa} show linear
identifiability at the optimum of a JEPA trained on stationary
transitions, a regime a shift leaves. Probe readings need
controls \citep{belinkov2022,hewitt2019}, linear ones have known limits
\citep{barin2026stopprobing}, and decodability does not imply use
\citep{elazar2021}. A refit probe can absorb a
deformation of the latent space that a frozen one exposes
\citep{interno2026observer}, so $W$ is fit once and kept frozen.

\section{Discussion}
\label{sec:discussion}

\textbf{What the procedure showed.} The steps agree in color, agree in part in square, and do not flag cog's mild loss (Sec.~\ref{sec:localize}). Two results merit checking on other models. First, in color the frozen probe's $R^2$ stays at
0.82--0.86 while success drops to 0.02, and no decoded-state cost beats the latent cost in any cell (App.~\ref{app:negative}); that the two
concern different latent directions is a hypothesis the split of
step 4, confounded with size, does not test. Second, the failing representation need not be the first one the shift reaches: the agent change alters the encoder's input, yet
only the predicted ranking breaks.

\textbf{Limitations.} \emph{Of the procedure.} Step 2's rule,
non-overlapping intervals against one reference, is uncalibrated
beyond these shifts and does not separate the encoder from the cost. The procedure was designed on the shifts
it is applied to.
\emph{Untested:} energy-matched splits of the color shift, predicted
motion under each action gain, and why the encoder alone recovers half
of square's success.
\emph{Of the evidence.} All fine-tuned models descend from a single
pretrained source model, with three fine-tuning seeds per cell; scratch
and shape-only cells have one seed, and \ZS{} cells are single
evaluations with episode-level intervals (cf.\
\citealp{peyrard2026variance}). All regimes share one learning rate and
epoch budget; tuning per regime could change the recovery ratios.
The interventions use one planner seed on a different machine
(App.~\ref{app:interventions}), against run-to-run noise of about 0.05
(App.~\ref{app:windows}), and probe the unadapted model only. Square changes size and
kinematics together; no world changes kinematics alone. One environment and one architecture, pretrained without appearance variety; a failed recolor speaks to this setup only.

{\small
\bibliographystyle{plainnat}

}

\appendix

\section{Experimental protocol}
\label{app:protocol}

\textbf{System.} ViT-tiny encoder over 64\,px frames, embedding
dimension 192, autoregressive predictor conditioned on action blocks,
SIGReg regularization, history of 3 frames: the LeWM architecture and
objective, trained by us on our data. One model step spans five
simulator steps; its action input is the block of five actions.

\textbf{Data.} One dataset per world, 10{,}000 episodes of about 200
simulator steps from the same weak scripted policy; a split of about
80/10/10 (8{,}020/950/1{,}030 episodes) derived from the dataset
identity, so every instrument evaluates the same held-out test episodes.
In color, the state trajectories are bit-identical to the source world's
(SHA-256 of states and actions over all 2M steps).

\textbf{Fine-tuning.} AdamW with learning rate $10^{-5}$, weight decay
$10^{-3}$ and a warmup-cosine schedule (1\% warmup), batch size 64,
gradient clipping at 1.0, SIGReg weight 0.09, at most 30 epochs with
early stopping on validation prediction error; all of this is shared by
every regime. Encoder-only adaptation freezes the predictor, its output
projection and the action encoder, and trains the encoder with its
projector; predictor-only adaptation freezes the encoder, its projector
and the action encoder, and trains the predictor with its output
projection; full fine-tuning trains everything. Frozen modules are kept in evaluation mode.
Seed 0 uses the first $K$ episodes; seeds 1 and 2 draw nested random
subsets ($K{=}20\subset100\subset1000$), recorded in each run's
provenance.

\textbf{Planner (main).} LeWM's protocol: CEM in latent space, horizon 5
model steps, 300 samples, 30 iterations, 30 elites, receding horizon 5
model steps, budget 50 simulator steps, goal offset 24 simulator steps, 100 test
episodes per seed, latent cost (squared distance of 192-dimensional
latents). \textbf{Planner (alternative).} 10
CEM iterations, receding horizon 1, budget 100 simulator steps; used only in
App.~\ref{app:artifacts}, item 6, and for the official checkpoint below.

\textbf{Official checkpoint.} The official LeWM checkpoint differs from
our models in input (224\,px frames, patch size 14) and data (20k expert
episodes), and expects actions normalized with statistics of its own
training data, which are not released. Fed actions normalized with ours,
it scores 0.02 under LeWM's protocol and 0.20 under the alternative one
(ours: 0.59 and 0.28 in the same batch); we read this as a mismatch of
action scales in our pipeline and make no comparison with it.

\textbf{Probe.} $W$ is a ridge probe ($\alpha=1$) fit once on the source
model's latents of source-world frames and used frozen everywhere: as the
rollout probe, for the paired-frame, predicted-motion and pair-divergence
analyses, and for every decoded cost. Its eight outputs are agent and
block position, block angle (sine, cosine) and two agent-velocity
coordinates, which a single frame does not carry ($R^2$ 0.03) and which
every analysis excludes; ``the rowspace of $W$'' is that of its six
valid rows.

\textbf{Oracles.} Computed with exact state restore
(App.~\ref{app:artifacts}, item 4), under the main protocol: source 0.97
and square 1.00 (on a stored file of test windows), color 0.94, cog 0.94,
shape-only 0.95.

\textbf{Controls.} The rollout probe reuses $W$ frozen at every horizon;
its reference, $W$'s $R^2$ on the encoded latents, stays flat over the horizon
in every world (0.91--0.98 in the source world), so a drop on predicted
states is not the probe failing. Goals are screened for at least 20\,px
of block displacement and are reachable by construction. Control runs
share CEM's random draws or a stored file of test windows (start state
and goal), so that compared models face identical problems. Every pooled
correlation is compared with a baseline that knows only each cell's
world, with a cell bootstrap stratified by world.

\textbf{Reproducibility.} Reported numbers are generated from stored run
artifacts (resolved configuration, run identifier, git commit, dataset
hash); \texttt{NUMBERS.md} maps them to those artifacts, and the script
that draws the figures reads only those artifacts.

\section{Measurement artifacts}
\label{app:artifacts}

Six measurement choices, each of which changes a conclusion; they fit
the failure taxonomy of \citet{joshi2026guardians}. (1)~$R^2$ on a constant target dimension is
1.0 for free: with two identically zero velocity dimensions in the
average, square reads as the most decodable world. (2)~Average $R^2$ depends on the
target parametrization: encoding the angle as sine and cosine moves
aggregates with no model change. (3)~The copy-last denominator of a
prediction-skill ratio varies 13-fold across worlds, so we report
absolute errors and let the ratio enter no correlation across cells
(Sec.~\ref{sec:measure}). (4)~An inexact restore of the simulator
state in the fixed set of plans (step 2) moves the block (median 7 to 31\,px) during
the first replanning step of every closed-loop episode. With exact
restore, closed-loop success is higher by 0.03 on average across cells, and by
0.10 for the source model (0.28 against 0.18) and the source oracle is 0.99 against 0.78
(replanning every step); the gap between the encoded and
predicted rankings differs by at most 0.03 in every cell. (5)~A probe
fit on a different world (a damped variant of PushT) is not the source
probe; every decoded quantity here uses $W$ (App.~\ref{app:protocol}). (6)~Replanning every model step with a terminal cost five steps ahead, a
protocol under which the planner keeps postponing arrival, gives the
source model 0.28 (0.18 with the inexact restore of item 4); the same
model reaches 0.57 under the main protocol.

\section{Success of every cell}
\label{app:tables}

Table~\ref{tab:success} lists every cell of Fig.~\ref{fig:dissociation}
and the recovery ratios quoted in Sec.~\ref{sec:results}.

\begin{table}[h]
\centering\small
\caption{Closed-loop success (mean of three seeds, 95\% interval clustered by episode and seed) and recovery ratio against \ff{} at the same $K$, paired by seed. LeWM's protocol, 100 test episodes per seed. \ZS{} and scratch: one model, episode-level interval.}
\label{tab:success}
\setlength{\tabcolsep}{4pt}
\begin{tabular}{llccc}
\toprule
world & regime & $K{=}20$ & $K{=}100$ & $K{=}1000$ \\
\midrule
color & \ZS{} & \multicolumn{3}{c}{0.02 \tiny[0.00, 0.05]} \\
 & \po{} & 0.06 \tiny[0.02, 0.11] & 0.04 \tiny[0.00, 0.09] & 0.10 \tiny[0.06, 0.14] \\
 & \eo{} & 0.32 \tiny[0.27, 0.37] & 0.57 \tiny[0.50, 0.63] & 0.61 \tiny[0.54, 0.69] \\
 & \ff{} & 0.26 \tiny[0.21, 0.31] & 0.41 \tiny[0.35, 0.48] & 0.56 \tiny[0.50, 0.62] \\
 & \po{} / \ff{} & 0.23 \tiny[0.07, 0.44] & 0.11 \tiny[0.00, 0.24] & 0.17 \tiny[0.10, 0.25] \\
 & \eo{} / \ff{} & 1.25 \tiny[1.00, 1.59] & 1.38 \tiny[1.19, 1.64] & 1.10 \tiny[0.98, 1.23] \\
 & scratch (all data) & \multicolumn{3}{c}{0.61 \tiny[0.51, 0.70]} \\
\midrule
square & \ZS{} & \multicolumn{3}{c}{0.00 \tiny[0.00, 0.00]} \\
 & \po{} & 0.46 \tiny[0.39, 0.52] & 0.77 \tiny[0.71, 0.83] & 0.91 \tiny[0.87, 0.94] \\
 & \eo{} & 0.34 \tiny[0.25, 0.42] & 0.44 \tiny[0.38, 0.50] & 0.63 \tiny[0.57, 0.69] \\
 & \ff{} & 0.59 \tiny[0.52, 0.65] & 0.88 \tiny[0.81, 0.95] & 0.96 \tiny[0.93, 0.99] \\
 & \po{} / \ff{} & 0.78 \tiny[0.63, 0.94] & 0.87 \tiny[0.79, 0.96] & 0.94 \tiny[0.90, 0.98] \\
 & \eo{} / \ff{} & 0.59 \tiny[0.45, 0.72] & 0.51 \tiny[0.44, 0.58] & 0.65 \tiny[0.60, 0.71] \\
 & scratch (all data) & \multicolumn{3}{c}{0.95 \tiny[0.90, 0.99]} \\
\midrule
cog & \ZS{} & \multicolumn{3}{c}{0.44 \tiny[0.35, 0.53]} \\
 & \po{} & 0.40 \tiny[0.31, 0.49] & 0.51 \tiny[0.42, 0.60] & 0.61 \tiny[0.53, 0.69] \\
 & \eo{} & 0.35 \tiny[0.28, 0.42] & 0.43 \tiny[0.38, 0.49] & 0.48 \tiny[0.41, 0.55] \\
 & \ff{} & 0.39 \tiny[0.34, 0.45] & 0.51 \tiny[0.42, 0.60] & 0.59 \tiny[0.53, 0.66] \\
 & \po{} / \ff{} & 1.02 \tiny[0.79, 1.27] & 1.01 \tiny[0.91, 1.12] & 1.03 \tiny[0.84, 1.24] \\
 & \eo{} / \ff{} & 0.90 \tiny[0.73, 1.09] & 0.85 \tiny[0.69, 1.06] & 0.80 \tiny[0.70, 0.91] \\
\midrule
source & own world & \multicolumn{3}{c}{0.57 \tiny[0.47, 0.66]} \\
shape-only & \ZS{} & \multicolumn{3}{c}{0.44 \tiny[0.34, 0.54]} \\
 & \po{} (one seed) & & 0.50 \tiny[0.41, 0.59] & \\
 & \eo{} (one seed) & & 0.54 \tiny[0.45, 0.63] & \\
 & \ff{} (one seed) & & 0.49 \tiny[0.39, 0.58] & \\
\bottomrule
\end{tabular}
\end{table}

\FloatBarrier
\section{Where the state lives and where the color shift goes}
\label{app:subspace}

\textbf{Data.} Latents of the source model on 12{,}000 test windows from
985 test episodes, with their true states; two-fold cross-validation with
folds split by episode; ridge ($\alpha=1$) on standardized inputs, $R^2$
averaged over the six valid state dimensions. The color shift $\Delta$
comes from the 500 paired renders of Sec.~\ref{sec:color} (three history
frames each).

\textbf{The rowspace of $W$ is one readout among many.} In the paired
renders (last history frame), the six directions $W$ reads hold 1.6\% of
the color shift's energy (a subspace's share is
$\sum\|P\Delta\|^2/\sum\|\Delta\|^2$ over states, $P$ its orthogonal
projector), against 3.1\% for random six-dimensional
subspaces (5--95\%: 2.8--3.4\%). But removing them leaves the state
almost as readable: a linear probe on the 186 remaining directions
reaches $R^2$ 0.92, an MLP 0.92, against 0.94 on the full latent. $W$
alone therefore does not say where the state lives; INLP removes every
linearly readable direction instead.

\textbf{INLP.} Each round fits the ridge probe on what is left, adds the
six directions it reads to the removed set, and refits a fresh probe on
the remaining directions to measure the $R^2$ left. Removing 12, 18, 24
and 30 directions leaves $R^2$ 0.81, 0.55, 0.15 and $-0.09$. At the same
counts the removed directions hold 2.5\%, 2.8\%, 3.0\% and 3.3\% of the
color shift's energy, against medians of 6.3\%, 9.4\%, 12.5\% and 15.7\%
for random directions. INLP bounds the linear readout of the state, not
where the state is encoded: an MLP (hidden layers of 256 and 128 units)
on the directions left after removing 24, 30 and 60 still reaches $R^2$
0.92, 0.92 and 0.91, against 0.93 on the full latent, where a fresh
ridge probe reaches 0.15, $-0.09$ and $-0.17$.

\textbf{A variance baseline.} Random directions are an incomplete
reference for where the shift goes, because the variance of the latents is not
spread evenly over directions. The 30 INLP directions hold 4.1\% of the
variance of the source latents, close to the shift's 3.3\%; the top 30
principal directions hold 26\% of the variance and 16\% of the shift; at
60 INLP directions the two shares are 17\% and 16\%. The shift is
therefore spread over the latent roughly like the latents' own variation
(somewhat less concentrated in the highest-variance directions), and it
falls little on the state directions because they carry little variance,
not because it avoids them.

\section{Predicted motion and pair divergence}
\label{app:motion}

\textbf{Predicted motion.} For each test window we decode, with $W$, the
predictor's rollout and the real frames at horizons $h=1,\dots,25$, and
measure the distance between the decoded agent (and block) position at
$h$ and at $h=1$, in units of each coordinate's standard deviation; we
report medians over windows. Comparing predicted with decoded real frames,
rather than with the true state, puts the probe's error on both sides.
At $h=5$ in square, the true agent moves 0.32 and the probe reads 0.28 in
the real frames; the unadapted predictor predicts 1.18, predictor-only
models 0.55 ($K{=}20$), 0.31--0.32 ($K{=}100$) and 0.29--0.30
($K{=}1000$), encoder-only models ($K{=}100$) 1.06--1.08. The square
block moves 0.59 predicted against 0.20 in the real frames. In the other
worlds predicted and decoded real-frame agent motion agree: 0.72 against 0.72 in
the source world (the true agent also moves 0.72), 0.65 against 0.66 in
color, 0.73 against 0.74 in cog.

\textbf{Direction of predicted motion.} We compare the predicted agent
displacement from $h=1$ to $h=5$ with the true one in each window,
keeping the windows in which the true agent moves. In square \ZS{} the
median cosine is 0.91 (above 0.5 in 74\% of windows), the predicted
displacement is 3.1 times as long as the true one, the component
along the true displacement is 2.4 times its length and the orthogonal
component 0.94 of it (over all windows: 0.92, 3.2 and 1.19). The same
three numbers are 1.00, 1.00 and 0.09 in the source world, 0.98, 0.86
and 0.16 in color \ZS{}, 0.96, 0.86--0.90 and 0.23--0.25 for square
\po{} at $K{=}100$, and 0.96--0.97, 2.6--2.8 and 0.65--0.75 for square
\eo{} at $K{=}100$. $W$ was fit on encoded latents; comparing with decoded
real frames bounds its error there, not on predicted latents far from
them, where it may extrapolate.

\textbf{Pair divergence.} Nearest-neighbor pairs of predicted square
states also drift apart faster than pairs from the real frames (1.99- against 1.36-fold
over 25 steps), and predictor-only adaptation removes the excess (1.00
against 1.36). With the predicted motion, this is evidence against a reading
in which square's predicted trajectories collapse toward a fixed point.

\section{Interventions on what the planner sees}
\label{app:interventions}

\textbf{Setup.} Both interventions plan with the unadapted source model
under the main protocol (App.~\ref{app:protocol}), seed 0, on 100 test
windows, and change only the latents or the actions that the predictor
and the cost receive; CEM, the cost and the simulator are untouched
(Table~\ref{tab:interventions}). They ran on a different machine (Apple
MPS backend) from the other runs (CUDA); on these windows the
unshifted planner scores 0.59 (0.57 on CUDA). Within each block of the
table every run faces the same windows, so differences to the reference
run are paired by episode.

\textbf{Color.} Every frame the planner encodes, context and goal, has a
color twin showing the same simulator state: taken from the color
dataset for the initial history and the goal (their states match the
source dataset's exactly), and rendered with the color world's agent
color after every step, with a check that rendering the same state in
the source colors reproduces the simulator's frame exactly. Both are
encoded, and the planner works on $z+\alpha P(z_{\text{color}}-z)$. $P$ is the identity, the orthogonal projector onto the
rowspace of $W$ in the raw latent metric (rank 6), or onto its
complement. Two known answers hold on real data. At $\alpha=0$ the
planner's actions are identical to the unshifted planner's (checked on
two episodes). At
$\alpha=1$ with $P$ the identity they are identical to those of the
planner run in the color world on the same windows for the whole first
plan (25 simulator steps) in all 100 episodes, and throughout in 29;
afterwards floating-point rounding in $z+(z_{\text{color}}-z)$ lets
CEM's samples drift apart, and success agrees in 99 episodes (0.05
against 0.06). The color \ZS{} of Fig.~\ref{fig:dissociation} (0.02)
uses the color dataset's own test windows. Projecting with all eight rows
of $W$, velocity rows included, gives the same picture: 0.51 for the
rowspace and 0.02 for its complement.

\textbf{Square.} The predictor receives the normalized form of $g\,a$
for every physical action $a$, in the candidate plans and in the executed
actions it conditions on; the simulator receives $a$, and $g=1$ is the
\ZS{} planner. CEM still samples and refines
the same normalized actions; only the predictor's reading of them
changes. The gains 1 to 0.15 were fixed before any run, $\nicefrac14$ as
the inverse of the fourfold excess of predicted agent travel (1.18 against
0.28 standard deviations), which is also the designed ratio of agent
speeds (about 5 against 20 pixels per step); 0.1 and 0.05 were chosen
after seeing the results of those gains. Every gain ran on the same windows,
so the best one is selected on them. Success peaks near $g=0.15$ and
falls on both sides, and availability follows it
(Table~\ref{tab:interventions}).

\begin{table}[h]
\centering\small
\caption{Interventions on what the planner sees: the unadapted source model, LeWM's protocol, 100 test windows, seed 0, Apple MPS backend. Success with a 95\% episode bootstrap; availability and selection at the first planning step; difference to the reference run, paired by episode. Every gain ran on the same windows, so the best one is selected on them.}
\label{tab:interventions}
\begin{tabular}{lcccc}
\toprule
setting & success & available & selected & difference \\
\midrule
\multicolumn{5}{l}{source world, latents $z+\alpha P\Delta$ (reference: $\alpha=0$)} \\
$P=I$, $\alpha=0$ & 0.59 \tiny[0.49, 0.68] & 0.76 & 0.43 & reference \\
$P=I$, $\alpha=0.25$ & 0.38 \tiny[0.29, 0.48] & 0.67 & 0.18 & $-0.21$ \tiny[$-0.32$, $-0.10$] \\
$P=I$, $\alpha=0.5$ & 0.16 \tiny[0.09, 0.24] & 0.43 & 0.04 & $-0.43$ \tiny[$-0.53$, $-0.32$] \\
$P=I$, $\alpha=0.75$ & 0.09 \tiny[0.04, 0.15] & 0.14 & 0.02 & $-0.50$ \tiny[$-0.61$, $-0.39$] \\
$P=I$, $\alpha=1$ & 0.05 \tiny[0.01, 0.10] & 0.05 & 0.00 & $-0.54$ \tiny[$-0.64$, $-0.44$] \\
rowspace of $W$ (rank 6), $\alpha=1$ & 0.54 \tiny[0.44, 0.64] & 0.83 & 0.40 & $-0.05$ \tiny[$-0.14$, $+0.03$] \\
its complement (rank 186), $\alpha=1$ & 0.05 \tiny[0.01, 0.10] & 0.13 & 0.01 & $-0.54$ \tiny[$-0.64$, $-0.43$] \\
color world, same windows & 0.06 \tiny[0.02, 0.11] & 0.05 & 0.00 & $-0.53$ \tiny[$-0.64$, $-0.43$] \\
\midrule
\multicolumn{5}{l}{square, predictor sees $g\,a$ (reference: $g=1$, \ZS{})} \\
$g=1$ (\ZS{}) & 0.00 \tiny[0.00, 0.00] & 0.06 & 0.00 & reference \\
$g=0.5$ & 0.06 \tiny[0.02, 0.11] & 0.16 & 0.02 & $+0.06$ \tiny[$+0.02$, $+0.11$] \\
$g=0.33$ & 0.21 \tiny[0.13, 0.30] & 0.28 & 0.06 & $+0.21$ \tiny[$+0.13$, $+0.30$] \\
$g=0.25$ & 0.28 \tiny[0.20, 0.37] & 0.40 & 0.17 & $+0.28$ \tiny[$+0.20$, $+0.38$] \\
$g=0.15$ & 0.40 \tiny[0.31, 0.50] & 0.39 & 0.21 & $+0.40$ \tiny[$+0.31$, $+0.49$] \\
$g=0.1$ & 0.35 \tiny[0.26, 0.44] & 0.25 & 0.12 & $+0.35$ \tiny[$+0.26$, $+0.45$] \\
$g=0.05$ & 0.24 \tiny[0.16, 0.32] & 0.08 & 0.05 & $+0.24$ \tiny[$+0.16$, $+0.32$] \\
\bottomrule
\end{tabular}
\end{table}

\section{Negative results: decoded costs and global latent maps}
\label{app:negative}

\textbf{Decoded cost with the source probe.} Planning with
$C_W=\|W\hat z-Wz_g\|^2$ (and a version that divides each coordinate by
the success threshold of the task), $W$ the
frozen source probe, does not beat the latent cost in any cell, with
three seeds. In
adapted square models it costs little (\ff{} $K{=}1000$: 0.93 against
0.96); with an adapted encoder it costs much (square \eo{} $K{=}100$:
0.17 against 0.44; color \eo{} $K{=}100$: 0.31 against 0.57), consistent with the adapted encoder moving the state away from where $W$
reads it. In
color \ZS{} and \po{} it stays at or below 0.10, although $W$ still reads
color latents at $R^2$ 0.82--0.86: the small part of the color shift that
reaches $W$ moves the decoded state by 0.58 (mean Euclidean distance over $W$'s
six outputs) before any prediction, more than the true state moves in
one model step (0.46),
too coarse for a cost that reads only $W$ (the latent cost is little affected by the same error;
App.~\ref{app:interventions}). On the fixed set of plans, the decoded cost of
encoded color latents ranks plans at Spearman 0.30 [0.24, 0.35] \ZS{} and
0.29--0.30 after \po{}, against 0.51 [0.46, 0.56] in the source world and
0.43--0.54 with an adapted encoder. On predicted latents it ranks color
plans well (0.51 \ZS{}), since every candidate is rolled out from the same
start, and planning with it still fails: the fixed set is blind to an
error shared by all candidates (Sec.~\ref{sec:method}). The goal is a
color frame too;
a plausible reading, untested, is that its decoded state
carries an error of the same size, so the planner aims near the goal
rather than at it. In square \ZS{} it gives 0.05. With a probe refit
on square in place of the source probe, a decoded cost gives 0.12--0.18
there.

\textbf{Global latent maps.} Fitting a map $g$ from color to source
latents on paired frames and planning with $g$ applied to context and
goal does not rescue color \ZS{}: none 0.02, mean shift 0.06, affine
(ridge 1000) 0.07, Procrustes 0.07. The control (mean shift fitted from
source to source) keeps the source at 0.54 against 0.57, so the map does
not break the planner. A shift that varies with the state
(Sec.~\ref{sec:color}) is not undone by a global map.

\section{Planner controls on the source model}
\label{app:windows}

Table~\ref{tab:windows} restricts the latent cost to subspaces defined by
$W$ on the source model and the same 100 source test windows, one run
each unless noted. The complement of the rowspace of $W$ (rank 6, its six
valid rows) plans as well as the full latent cost (0.64, against
0.55--0.65 in three runs of the latent cost) and carries 99\% of it on
the planner's candidates. The rowspace alone and costs decoded through
$W$ plan lower (0.35 to 0.45), and a random six-dimensional subspace
gives 0.49; with one run each and intervals about $\pm0.10$, we do not
rank these against each other. The spread of the three latent-cost runs
on the same windows and seed is the run-to-run noise of CEM on this
hardware, close to the binomial standard deviation at 100 episodes
(about 0.05). Adding $W$'s two velocity rows changes nothing: 0.65 for
the complement, 0.49 for a random eight-dimensional subspace and 0.41 for
the rowspace. In closed loop under zero-shot transfer the
complement cost tracks the latent cost in every world (source 0.59
against 0.57, cog 0.40 against 0.42--0.44, color 0.04 against 0.02,
square 0.01 against 0.00): discarding the directions $W$ reads neither
rescues color nor harms the source world.

\begin{table}[h]
\centering\small
\caption{Planner costs on the source model and the same 100 source test windows (seed 0, LeWM's protocol). Rows with several entries are repeated runs; their spread is the run-to-run noise of CEM on this hardware. Lower block: closed loop, \ZS{}, 100 episodes per world.}
\label{tab:windows}
\begin{tabular}{lc}
\toprule
cost & success \\
\midrule
latent (full 192 dims) & 0.65 \tiny[0.55, 0.74]; 0.58 \tiny[0.49, 0.68]; 0.55 \tiny[0.45, 0.65] \\
complement of the rowspace of $W$ (rank 6) & 0.64 \tiny[0.55, 0.73] \\
random six-dimensional subspace & 0.49 \tiny[0.39, 0.60] \\
rowspace of $W$ (rank 6) & 0.35 \tiny[0.25, 0.45] \\
decoded through $W$ & 0.43 \tiny[0.33, 0.53] \\
decoded through $W$, threshold units & 0.45 \tiny[0.36, 0.54] \\
simulator oracle & 0.97 \tiny[0.93, 1.00] \\
\midrule
\multicolumn{2}{l}{closed loop, \ZS{}: complement of $W$ (rank 6) against latent} \\
\quad cog & 0.40 \tiny[0.31, 0.49] vs 0.42 \tiny[0.33, 0.52]; 0.44 \tiny[0.35, 0.54] \\
\quad color & 0.04 \tiny[0.01, 0.08] vs 0.02 \tiny[0.00, 0.05] \\
\quad source & 0.59 \tiny[0.50, 0.69] vs 0.57 \tiny[0.47, 0.67] \\
\quad square & 0.01 \tiny[0.00, 0.03] vs 0.00 \tiny[0.00, 0.00] \\
\bottomrule
\end{tabular}
\end{table}

\end{document}